\documentclass[10pt,twocolumn,letterpaper]{article}

\usepackage[pagenumbers]{cvpr} 

\usepackage{booktabs}
\usepackage{multirow}
\usepackage{amssymb}
\usepackage{booktabs} 
\usepackage{xcolor}
\usepackage{colortbl} 
\definecolor{cvprblue}{rgb}{0.21,0.49,0.74}
\usepackage[pagebackref,breaklinks,colorlinks,allcolors=cvprblue]{hyperref}

\def\confName{CVPR}
\def\confYear{2027}

\title{ReGeoVLN: Reliability-Guided Geometric State Learning for \\
Vision-Language Navigation}
\author{%
\begin{tabular}{@{}cccc@{}}
Ruiqi Zeng\textsuperscript{*} &
Han Zhou\textsuperscript{*} &
Lucy Jiao &
Zhejia Wen
\end{tabular}\\[0.6em]
\begin{tabular}{@{}ccc@{}}
Jianya Guo &
Tengteng Pan\textsuperscript{\ensuremath{\dagger}} &
Xiao Song\textsuperscript{\ensuremath{\dagger}} \\
&
{\small\ttfamily pantengteng@senseauto.com} &
{\small\ttfamily songxiao@sensetime.com}
\end{tabular}\\[0.6em]
SenseTime Research\\[0.3em]
{\small \textsuperscript{*}Equal Contribution\hspace{2.2em}%
\textsuperscript{\ensuremath{\dagger}}Corresponding Authors}
}

\begin{document}
\maketitle
\begin{abstract}
Existing Vision-Language Navigation (VLN) methods often lack explicit modeling of action-induced geometric state changes. However, learning such transitions from RGB observations is challenging, as estimated geometric states can be unreliable due to occlusions, dynamic objects, and reconstruction errors. To this end, we propose ReGeoVLN, a reliability-guided geometric state learning framework for VLN. ReGeoVLN uses \textbf{Adaptive Feature Fusion} to combine multi-view geometric features from VGGT with semantic features from Qwen2.5-VL, producing geometry-aware representations for navigation. \textbf{Action-Conditioned Geometric State Learning} then predicts subsequent geometric states conditioned on navigation actions, providing explicit supervision for action-dependent spatial changes. Since the geometric targets used for this prediction may contain errors, \textbf{Reliability-Guided Transition Supervision} estimates cross-frame geometric consistency via depth reprojection using predicted depth and camera motion, and adaptively weights the transition loss accordingly. The transition targets and reliability estimation are used only during training, while inference requires only RGB observations and language instructions. Experiments show that ReGeoVLN achieves substantial improvements in navigation performance on the R2R-CE and RxR-CE benchmarks, demonstrating the effectiveness of our design.
\end{abstract}
    
\section{Introduction}
\label{sec:intro}

Multimodal large language models (MLLMs) have broadened the scope of embodied decision-making by integrating visual perception and language understanding~\cite{zhang2026embodied,anderson2018vision,gu2022vision}. Vision-language navigation (VLN) requires an agent to follow natural-language instructions based on sequential visual observations and navigate to a target in an unseen environment~\cite{cheng2024navila,cui2024survey,wei2026streamvln,yang2026gavln,zhu2026navida}. Recent advances in instruction understanding and temporal context modeling have improved navigation policies. However, successful navigation also requires the ability to interpret spatial relationships and anticipate the effects of actions on subsequent observations. As an agent turns, moves forward, or navigates around obstacles, it must associate its actions with changes in the surrounding environment. This motivates the development of representations that capture both semantic information and action-dependent geometric changes.

Geometric information provides spatial context complementary to visual-semantic features. Existing approaches incorporate depth cues, spatial maps, and geometry-aware representations into navigation policies~\cite{chen2022think,an2024etpnav,zeng2026janusvln,pham2026adageovln}. Geometry foundation models further enable the extraction of scene structure directly from RGB observations~\cite{wang2025vggt}. However, \textit{using geometric features as policy inputs does not by itself provide supervision for how those features should evolve after an action}. In policies trained primarily to predict navigation actions, the relationship between actions and subsequent geometric changes is not explicitly supervised. An action-conditioned geometric prediction objective provides an additional learning signal by associating the current representation and executed action with the subsequent representation. In this work, we define the geometric state as a compact latent representation of the observed surroundings, obtained by aggregating geometry-aware features extracted from an observation window.

Using the estimated geometric representation as a transition target introduces another challenge: \textit{its reliability depends on the quality of the estimated geometry}. Occlusions, dynamic objects, and reconstruction errors may lead to inconsistent geometric estimates across observations. Under uniform transition supervision, targets derived from unreliable estimates receive the same weight as those supported by consistent geometric observations. Therefore, an important question is how to exploit action-conditioned geometric transitions as an auxiliary learning signal while accounting for variations in target reliability. Depth reprojection provides a means of assessing geometric consistency between consecutive observations. This consistency can serve as a proxy for the reliability of transition supervision and determine the relative contribution of each transition to the learning objective.

We propose \textbf{ReGeoVLN}, a Reliability-Guided Geometric State Learning framework for VLN. ReGeoVLN extracts semantic features using Qwen2.5-VL~\cite{bai2025qwen25vltechnicalreport} and geometry-aware features using VGGT~\cite{wang2025vggt}, which processes the current RGB frame together with a bounded window of recent observations. \textbf{Adaptive Feature Fusion} integrates these features through a gated fusion mechanism to construct geometry-aware representations for navigation. During training, \textbf{Action-Conditioned Geometric State Learning} predicts the subsequent geometric state conditioned on the current state and executed action, using the geometric representation extracted from the post-action observation as the prediction target. The resulting transition objective is jointly optimized with the navigation objective. To account for inconsistencies in the estimated geometric targets, \textbf{Reliability-Guided Transition Supervision} evaluates cross-frame geometric consistency through depth reprojection using predicted depth and camera motion, and employs the resulting reliability weights to adaptively modulate the transition loss. During inference, the navigation policy predicts actions using only the language instruction and RGB observations available up to the current step. Future observations and reprojection-based reliability weights are used exclusively to construct auxiliary transition supervision during training.

Our contributions are as follows:
\begin{itemize}
    \item We propose ReGeoVLN, a VLN framework that combines semantic and geometric features with an action-conditioned geometric state learning objective. Consecutive RGB observations provide supervision for predicting subsequent latent geometric states.
    \item We introduce a reliability-guided transition objective that uses cross-frame depth-reprojection consistency to weight estimated geometric targets, accounting for variation in the consistency of auxiliary supervision.
    \item Extensive experiments on R2R-CE and RxR-CE demonstrate the effectiveness of ReGeoVLN, while ablation studies validate the complementary benefits of action-conditioned geometric state learning and reliability-guided supervision for navigation performance.
\end{itemize}
\section{Related Work}
\label{sec:related_work}

\paragraph{Vision-Language Navigation.}
Vision-language navigation (VLN) requires agents to follow natural-language instructions using sequential visual observations~\cite{anderson2018vision}. Continuous-environment VLN extends navigation beyond predefined graphs to executable motion actions~\cite{krantz2020beyond}. DUET and ETPNav employ topological representations for spatial reasoning and planning~\cite{chen2022think,an2024etpnav}. Recent methods leverage vision-language models for instruction grounding and navigation reasoning~\cite{zhou2024navgpt,lin2025navcot,cheng2024navila}. StreamVLN models temporal context over visual histories~\cite{wei2026streamvln}, while NaVIDA introduces inverse-dynamics supervision to enhance action-related learning~\cite{zhu2026navida}. These advances motivate learning representations that explicitly capture action-dependent spatial changes.

\paragraph{Geometric Representations for Navigation.}
Explicit spatial representations organize observations into grid memories and bird's-eye-view scene graphs to support spatial reasoning~\cite{wang2023gridmm,liu2023bird}. Reconstruction models such as DUSt3R and VGGT also infer scene geometry from RGB observations, providing transferable geometric representations~\cite{wang2024dust3r,wang2025vggt}. Navigation methods use these representations through feature fusion, spatial memory, and structured aggregation. JanusVLN maintains separate spatial-geometric and visual-semantic implicit memories~\cite{zeng2026janusvln}. AdaGeoVLN couples geometric features from multiple network depths to policy stages and selects historical geometric states using instruction relevance, geometric confidence, and transition novelty~\cite{pham2026adageovln}. GA-VLN combines depth-projected visual features with pretrained geometric features in a BEV representation, using RGB-D inputs for explicit projection~\cite{yang2026gavln}. Building on geometric feature fusion, ReGeoVLN studies how observed geometric states can provide action-conditioned transition supervision during training.

\paragraph{Predictive Modeling and Geometric Consistency.}
Predictive models relate navigation actions to future observations or latent states. Navigation World Models generate future visual observations conditioned on past observations and actions, while NavMorph models latent environmental dynamics for planning and policy refinement in continuous VLN~\cite{bar2025nwm,yao2025navmorph}. NaVIDA further incorporates inverse-dynamics supervision into navigation policy learning, establishing action-grounded visual dynamics as an auxiliary training objective~\cite{zhu2026navida}. ReGeoVLN instead predicts the subsequent latent geometric state from the current state and executed action. The target is extracted from the post-action observation, making its reliability dependent on estimated geometry. Related work on self-supervised depth and camera-motion estimation uses cross-view geometric constraints, reprojection objectives, and masking to address inconsistent observations~\cite{mahjourian2018unsupervised,godard2019digging,bian2021scdepth}. ReGeoVLN uses cross-frame depth-reprojection agreement as a proxy for auxiliary target reliability and applies the resulting weights to the geometric transition loss.

\section{Method}
\label{sec:method}

\subsection{Preliminaries}

\begin{figure*}[t]
    \centering
    \includegraphics[width=\textwidth]{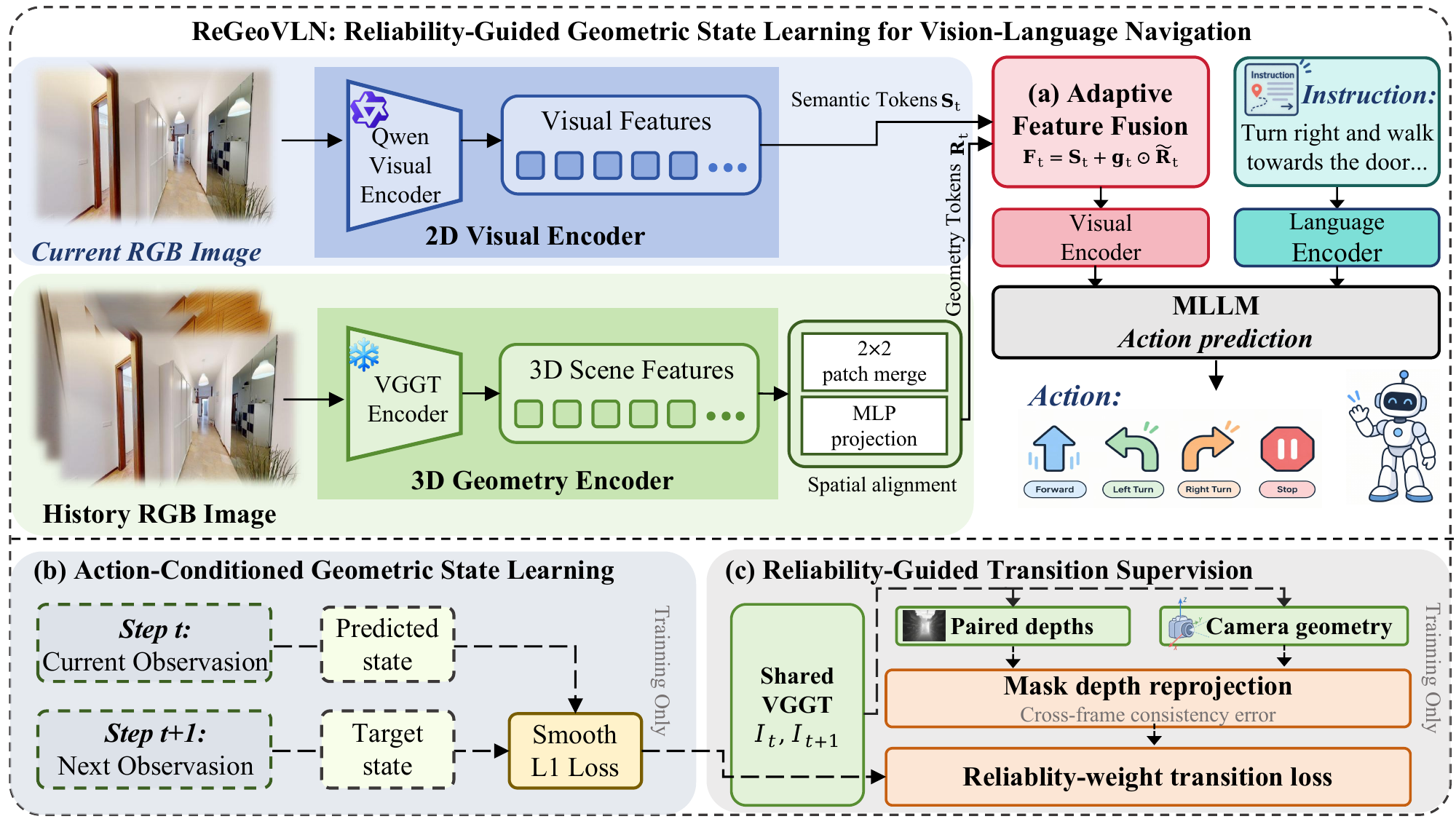}
    \caption{\textbf{Overview of the proposed ReGeoVLN framework.}}
    \label{fig:framework}
\end{figure*}

\paragraph{Navigation Task Formulation.}
Vision-language navigation requires an agent to follow a natural-language instruction $\mathcal{I}$ using sequential visual observations. At step $t$, the agent receives the current egocentric RGB image $I_t\in\mathbb{R}^{3\times H\times W}$ and a sampled history $\mathcal{H}_t$ of preceding observations. The policy predicts an action from the discrete action space
\begin{equation}
\mathcal{A}=\{\text{move forward},\text{turn left},
\text{turn right},\text{stop}\}.
\end{equation}
Here, $a_t$ denotes the action executed between observations $I_t$ and $I_{t+1}$.

\paragraph{Visual Geometry-Grounded Transformer.}
We adopt VGGT~\cite{wang2025vggt} as a pretrained geometric feature extractor to capture scene structure from multi-view RGB observations. At step $t$, VGGT takes a bounded window of recent observations as input:
\begin{equation}
\mathcal{W}_t=(I_{b_t},\ldots,I_t),
\qquad b_t=\max(0,t-K+1),
\end{equation}
where $K\geq2$ denotes the maximum number of input frames. By jointly processing these observations, VGGT produces geometric features, depth maps, and camera poses:
\begin{equation}
\left(
\{\mathbf{G}_i\}_{i=b_t}^{t},
\{(D_i^{(t)},\mathbf{P}_i^{(t)})\}_{i=b_t}^{t}
\right)
=
\operatorname{VGGT}(\mathcal{W}_t),
\end{equation}
where $\mathbf{G}_i$ denotes the geometric features of frame $i$, while $D_i^{(t)}$ and $\mathbf{P}_i^{(t)}$ represent its predicted depth and camera pose, respectively. The superscript $(t)$ indicates that these estimates are obtained from the same observation window $\mathcal{W}_t$.

\subsection{Overall Framework}

As illustrated in Fig.~\ref{fig:framework}, ReGeoVLN combines visual-semantic representations from Qwen2.5-VL-3B~\cite{bai2025qwen25vltechnicalreport} with geometric features from VGGT-1B. \textbf{Adaptive Feature Fusion} integrates these representations to provide geometric features for navigation. During training, \textbf{Action-Conditioned Geometric State Learning} predicts subsequent geometric states conditioned on executed actions, while \textbf{Reliability-Guided Transition Supervision} weights the auxiliary objective according to cross-frame geometric consistency. The navigation and auxiliary objectives are jointly optimized. At inference, the policy requires only language instructions and RGB observations available up to the current step. Future observations and reprojection-based reliability weights are used exclusively for auxiliary supervision during training.

\subsection{Adaptive Feature Fusion}

We extract complementary semantic and geometric features from Qwen2.5-VL and VGGT, respectively. Given the current RGB observation $I_t$, the semantic tokens are obtained from the Qwen visual encoder and vision-language projector:
\begin{equation}
\mathbf{S}_t =
\operatorname{Projector}_{Q}
\left(
\operatorname{Encoder}_{Q}(I_t)
\right).
\end{equation}

For the geometric representation, we use the current-frame features $\mathbf{G}_t$ produced by VGGT from the observation window $\mathcal{W}_t$. We apply $2\times2$ patch merging and an MLP projection to obtain the geometric tokens:
\begin{equation}
\mathbf{R}_t =
\operatorname{MLP}
\left(
\operatorname{PatchMerge}_{2\times2}
(\mathbf{G}_t)
\right).
\end{equation}

To align the geometric features with the semantic representation, we employ a trainable alignment module followed by adaptive gated residual fusion:
\begin{equation}
\widetilde{\mathbf{R}}_t =
\operatorname{Align}(\mathbf{R}_t),
\end{equation}
\begin{equation}
\mathbf{g}_t =
\sigma\left(\operatorname{MLP}
([\mathbf{S}_t;\widetilde{\mathbf{R}}_t])\right),
\qquad
\mathbf{F}_t =
\mathbf{S}_t+
\mathbf{g}_t\odot\widetilde{\mathbf{R}}_t,
\end{equation}
where $\sigma(\cdot)$ denotes the sigmoid function and
$\odot$ denotes element-wise multiplication.
The gate adaptively controls the contribution of geometric
features while preserving the semantic representation
through a residual connection. The resulting fused
representation provides complementary semantic and
geometric cues for subsequent navigation decisions.

\subsection{Action-Conditioned Geometric State Learning}

The geometric features used for state learning are the current-frame tokens after VGGT has jointly processed the views in $\mathcal{W}_t$. We aggregate these context-conditioned tokens to obtain a compact representation associated with the current step:
\begin{equation}
\mathbf{s}_t=
\phi\left(\operatorname{AvgPool}(\mathbf{R}_t)\right),
\end{equation}
where $\operatorname{AvgPool}$ averages over the current-frame token dimension and $\phi$ maps the pooled feature to a $d_s$-dimensional latent state. This representation captures the geometry associated with the current observation while incorporating context from recent views.

Let $a_t$ denote the action executed after observing $I_t$ and before receiving $I_{t+1}$. An action-embedding function $\psi$ maps the discrete action to a continuous vector. The transition module predicts the subsequent geometric state conditioned on the current state and executed action:
\begin{equation}
\widehat{\mathbf{s}}_{t+1}
=
f_{\theta}
\left([\mathbf{s}_t\Vert\psi(a_t)]\right).
\end{equation}

After action execution, the new observation updates the local window to $\mathcal{W}_{t+1}$. VGGT processes this window, and the same pooling and projection operations produce the target state:
\begin{equation}
\mathbf{s}_{t+1}
=
\phi\left(\operatorname{AvgPool}(\mathbf{R}_{t+1})\right).
\end{equation}

For a transition sample $i$, the discrepancy between the
predicted and target next latent states is measured using
Smooth L1 loss~\cite{girshick2015fast}:
\begin{equation}
\ell_{\mathrm{trans}}^{(i)}
=
\operatorname{SmoothL1}\left(
\widehat{\mathbf{s}}_{t+1}^{(i)},
\mathbf{s}_{t+1}^{(i)}
\right).
\end{equation}
The target is extracted from the post-action RGB observation using the updated geometric window. This objective provides an auxiliary learning signal for relating executed actions to subsequent changes in the geometry-aware representation.

\subsection{Reliability-Guided Transition Supervision}

The geometric state obtained after action execution is estimated from RGB observations and may be affected by occlusions, dynamic objects, and reconstruction errors. Uniform transition supervision treats all estimated targets equally, regardless of their geometric consistency. We therefore use cross-frame depth reprojection to estimate geometric consistency and derive a reliability weight for each transition. This consistency score serves as a proxy for target reliability rather than a direct measurement of geometric accuracy.

\begin{figure}[!t]
    \centering
    \begin{minipage}{\linewidth}
        \centering
        \includegraphics[width=\linewidth]{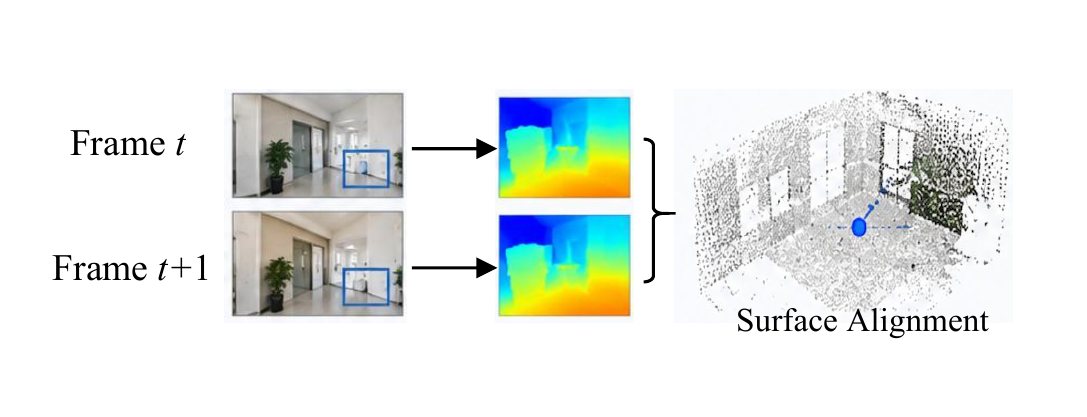}

        \small (a) Surface Alignment
    \end{minipage}

    \vspace{0.3em}

    \begin{minipage}{\linewidth}
        \centering
        \includegraphics[width=\linewidth]{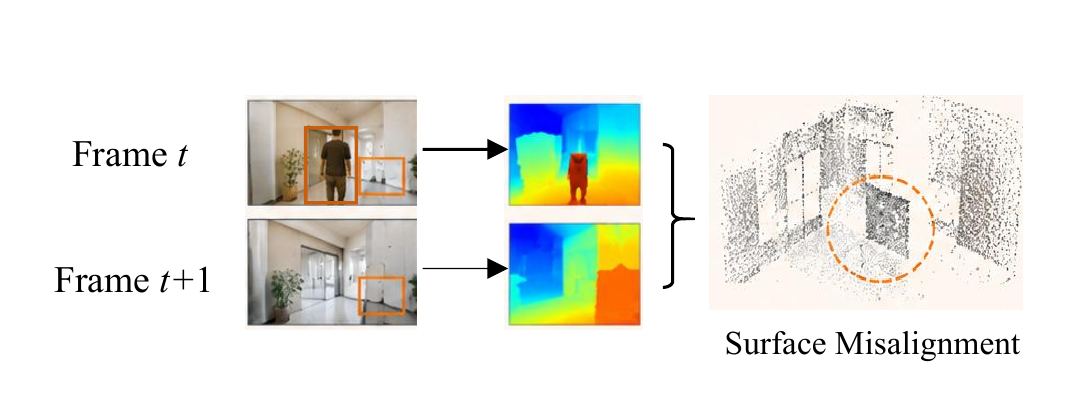}

        \small (b) Surface Misalignment
    \end{minipage}

    \caption{\textbf{Cross-frame depth-reprojection consistency under surface alignment and misalignment.}}
    \label{fig:surface-consistency}
\end{figure}

For each training pair $(I_t,I_{t+1})$, reprojection uses $D_t^{(t+1)}$, $D_{t+1}^{(t+1)}$, $\mathbf{P}_t^{(t+1)}$, and $\mathbf{P}_{t+1}^{(t+1)}$, jointly estimated from $\mathcal{W}_{t+1}$. These estimates belong to the same local reconstruction. For simplicity, we omit the window superscript in the following derivation. Let $\mathbf{P}_t$ and $\mathbf{P}_{t+1}$ denote homogeneous world-to-camera poses, $\mathbf{K}_t$ and $\mathbf{K}_{t+1}$ the intrinsic matrices at the depth-map resolutions, and $D_t$ and $D_{t+1}$ the predicted depths measured along the camera axes. The relative transformation and depth reprojection are defined as
\begin{equation}
\begin{aligned}
\mathbf{T}_{t\rightarrow t+1}
&=\mathbf{P}_{t+1}\mathbf{P}_t^{-1},\\
\mathbf{X}_t(\mathbf{u})
&=D_t(\mathbf{u})\mathbf{K}_t^{-1}\bar{\mathbf{u}},\\
\mathbf{X}'_{t+1}(\mathbf{u})
&=\mathbf{R}_{\mathrm{rel}}\mathbf{X}_t(\mathbf{u})
+\mathbf{t}_{\mathrm{rel}},\\
\hat{\mathbf{u}}_{t+1}
&=\pi\left(\mathbf{K}_{t+1}
\mathbf{X}'_{t+1}(\mathbf{u})\right),\\
\hat{z}_{t\rightarrow t+1}(\mathbf{u})
&=[\mathbf{X}'_{t+1}(\mathbf{u})]_3,
\end{aligned}
\end{equation}
where $\mathbf{R}_{\mathrm{rel}}$ and $\mathbf{t}_{\mathrm{rel}}$ are the rotation and translation components of $\mathbf{T}_{t\rightarrow t+1}$, $\bar{\mathbf{u}}=(u,v,1)^{\mathsf T}$ denotes the homogeneous source pixel, and $\pi((x,y,z)^{\mathsf T})=(x/z,y/z)^{\mathsf T}$ performs perspective division. The transformed depth $\hat{z}_{t\rightarrow t+1}$ is resampled at $\hat{\mathbf{u}}_{t+1}$ onto the target image grid, producing $\hat{D}_{t\rightarrow t+1}$.

We compute the mean absolute depth discrepancy over valid reprojected pixels:
\begin{equation}
e_{\mathrm{geo}}=
\frac{1}{|\mathcal{X}|}
\sum_{\mathbf{x}\in\mathcal{X}}
\left|
D_{t+1}(\mathbf{x})-
\hat{D}_{t\rightarrow t+1}(\mathbf{x})
\right|.
\end{equation}
Here, $\mathcal{X}$ denotes the nonempty set of reprojected pixels that lie within the target image and pass the outlier filter. A smaller discrepancy indicates stronger agreement between the transformed source depth and the target depth, as illustrated in Fig.~\ref{fig:surface-consistency}.

We convert the reprojection error into a reliability weight for each transition:
\begin{equation}
w_r=
\exp\left(
-\tau\,\operatorname{sg}(e_{\mathrm{geo}})
\right),
\end{equation}
where $\tau>0$ controls the sensitivity to geometric inconsistency and $\operatorname{sg}$ denotes the stop-gradient operation. Lower reprojection errors yield higher reliability weights. Each weight is a scalar associated with a transition rather than a per-pixel weight for state regression.

The reliability-weighted auxiliary objective is defined as
\begin{equation}
\mathcal{L}_{\mathrm{reg}}=
\frac{
\sum_{i\in\mathcal{B}}
w_r^{(i)}\ell_{\mathrm{trans}}^{(i)}
}{
\sum_{i\in\mathcal{B}}w_r^{(i)}+\varepsilon
},
\end{equation}
where $\mathcal{B}$ denotes a training batch and $\varepsilon$ is a numerical stabilizer. The navigation and auxiliary transition objectives are optimized jointly:
\begin{equation}
\mathcal{L}=
\mathcal{L}_{\mathrm{nav}}+
\lambda_{\mathrm{reg}}\mathcal{L}_{\mathrm{reg}},
\end{equation}
where $\lambda_{\mathrm{reg}}$ controls the contribution of auxiliary transition supervision. The resulting objective allows geometric state transitions to contribute according to the consistency of their estimated targets.

\section{Experiments}
\label{sec:experiments}

\subsection{Experimental Setup}

\paragraph{Implementation Details.}
ReGeoVLN uses Qwen2.5-VL-3B~\cite{bai2025qwen25vltechnicalreport} as its navigation
backbone, together with a frozen VGGT encoder~\cite{wang2025vggt}
for geometric feature extraction. The Qwen visual encoder and VGGT
remain frozen during training, while the vision-language projector,
language model, and additional geometric alignment, fusion,
state-projection, and transition modules are trainable. Following
the training setup of NaVIDA~\cite{zhu2026navida}, we train the
model for one epoch using AdamW with a learning rate of $2\times10^{-5}$,
linear decay, a global batch size of 64, and four gradient accumulation
steps. The policy receives the current RGB image separately from
up to eight historical observations, which are uniformly subsampled
when necessary. VGGT processes the current frame together with at
most $K-1$ recent consecutive frames, according to the local
observation window defined in Sec.~\ref{sec:method}. At inference,
ReGeoVLN uses only language instructions and available RGB
observations, without requiring measured depth or external odometry.

\paragraph{Benchmarks and Metrics.}
We evaluate ReGeoVLN using the Habitat simulator~\cite{savva2019habitat} on the validation-unseen splits of R2R-CE~\cite{anderson2018vision}
and RxR-CE~\cite{ku2020room}. Following standard evaluation protocols,
we report Navigation Error (NE), Oracle Success Rate (OSR),
Success Rate (SR), and Success weighted by Path Length (SPL) on
R2R-CE, and NE, SR, and SPL on RxR-CE. We also report nDTW scores on RxR-CE when available
to facilitate comparison with existing methods.

\paragraph{Training Data.}
We follow the training data configuration adopted by recent VLN
methods~\cite{wei2026streamvln,zeng2026janusvln,zhu2026navida}.
The training data are collected from Matterport3D~\cite{chang2017matterport3d}
and Habitat-Matterport 3D~\cite{ramakrishnan2021habitatmatterport3d},
including R2R-CE (10,819 trajectories), RxR-CE (19,990 trajectories),
ScaleVLN~\cite{wang2023scaling}, and DAgger~\cite{ross2011reduction}.
Following NaVIDA~\cite{zhu2026navida}, we use hierarchical
probabilistic action chunking (HPAC) to divide trajectories into
non-overlapping subsequences, yielding approximately 2.4M IDS
triplets and 2.8M chunked VLN samples.
For geometric state learning, we additionally construct
transition pairs from consecutive RGB observations and
the actions executed between them.
These pairs supervise the prediction of subsequent latent geometric
states, with reliability weights estimated from the consistency
of depth reprojection between consecutive frames.

\subsection{Main Results}

\begin{table*}[t]
    \centering
    \caption{
    \textbf{Comparison on R2R-CE and RxR-CE Val-Unseen.}
    Pano., Odo., Depth, and S.RGB denote panoramic
    observations, external odometry, measured depth,
    and monocular RGB observations, respectively.
    NE is measured in meters; all other metrics
    are percentages.
    Best and second-best results among the listed
    methods are highlighted in bold and underlined.
    A dash indicates an unreported result.
    }
    \label{tab:main_results}
    \small
    \setlength{\tabcolsep}{3pt}
    \renewcommand{\arraystretch}{1.15}
    \resizebox{\textwidth}{!}{%
    \begin{tabular}{@{}lccccrrrrrrrr@{}}
        \toprule
        Method
        & \multicolumn{4}{c}{Observation}
        & \multicolumn{4}{c}{R2R-CE}
        & \multicolumn{4}{c}{RxR-CE} \\
        \cmidrule(lr){2-5}
        \cmidrule(lr){6-9}
        \cmidrule(lr){10-13}
        & Pano. & Odo. & Depth & S.RGB
        & NE $\downarrow$ & OSR $\uparrow$
        & SR $\uparrow$ & SPL $\uparrow$
        & NE $\downarrow$ & SR $\uparrow$
        & SPL $\uparrow$ & nDTW $\uparrow$ \\
        \midrule

        HPN+DN~\cite{krantz2021waypoint}
        & $\checkmark$ & $\checkmark$ & $\checkmark$ & $\times$
        & 6.31 & 40.0 & 36.0 & 34.0
        & -- & -- & -- & -- \\

        Sim2Sim~\cite{gordon2019splitnet}
        & $\checkmark$ & $\checkmark$ & $\checkmark$ & $\times$
        & 6.07 & 52.0 & 43.0 & 36.0
        & -- & -- & -- & -- \\

        VLN$\circlearrowright$BERT~\cite{hong2022bridging}
        & $\checkmark$ & $\checkmark$ & $\checkmark$ & $\times$
        & 5.74 & 53.0 & 44.0 & 39.0
        & 8.98 & 27.0 & 22.6 & 46.7 \\

        Ego2-Map~\cite{hong2023learning}
        & $\checkmark$ & $\checkmark$ & $\checkmark$ & $\times$
        & 5.54 & 56.0 & 47.0 & 41.0
        & -- & -- & -- & -- \\

        DreamWalker~\cite{wang2023dreamwalker}
        & $\checkmark$ & $\checkmark$ & $\checkmark$ & $\times$
        & 5.53 & 59.0 & 49.0 & 44.0
        & -- & -- & -- & -- \\

        AO-Planner~\cite{chen2025affordances}
        & $\checkmark$ & $\times$ & $\checkmark$ & $\times$
        & 5.55 & 59.0 & 47.0 & 33.0
        & 7.06 & 43.3 & 30.5 & 50.1 \\

        g3D-LF~\cite{wang2025g3dlf}
        & $\times$ & $\checkmark$ & $\checkmark$ & $\checkmark$
        & 5.70 & 59.5 & 47.2 & 34.6
        & -- & -- & -- & -- \\

        Seq2Seq~\cite{krantz2020beyond}
        & $\times$ & $\times$ & $\checkmark$ & $\checkmark$
        & 7.77 & 37.0 & 25.0 & 22.0
        & 12.10 & 13.9 & 11.9 & 30.8 \\

        NaVid-4D~\cite{liu2025navid4d}
        & $\times$ & $\times$ & $\checkmark$ & $\checkmark$
        & 5.99 & 55.7 & 43.8 & 37.1
        & -- & -- & -- & -- \\

        NavMorph~\cite{yao2025navmorph}
        & $\times$ & $\times$ & $\checkmark$ & $\checkmark$
        & 5.75 & 56.9 & 47.9 & 33.2
        & 8.85 & 30.8 & 22.8 & 44.2 \\

        InternVLA-N1-S1+S2~\cite{internnav2025}
        & $\times$ & $\checkmark$ & $\times$ & $\checkmark$
        & -- & -- & -- & --
        & 5.91 & 53.5 & 46.1 & \underline{65.3} \\

        \midrule

        NaVid~\cite{zhang2024navid}
        & $\times$ & $\times$ & $\times$ & $\checkmark$
        & 5.47 & 49.1 & 37.4 & 35.9
        & -- & -- & -- & -- \\

        NaVILA~\cite{cheng2024navila}
        & $\times$ & $\times$ & $\times$ & $\checkmark$
        & 5.22 & 62.5 & 54.0 & 49.0
        & 6.77 & 49.3 & 44.0 & 58.8 \\

        Uni-NaVid~\cite{zhang2025uninavid}
        & $\times$ & $\times$ & $\times$ & $\checkmark$
        & 5.58 & 53.3 & 47.0 & 42.7
        & 6.24 & 48.7 & 40.9 & -- \\

        StreamVLN~\cite{wei2026streamvln}
        & $\times$ & $\times$ & $\times$ & $\checkmark$
        & 4.98 & 64.2 & 56.9 & 51.9
        & 6.22 & 52.9 & 46.0 & 61.9 \\

        JanusVLN~\cite{zeng2026janusvln}
        & $\times$ & $\times$ & $\times$ & $\checkmark$
        & 4.78 & 65.2 & 60.5 & \textbf{56.8}
        & 6.06 & 56.2 & 47.5 & 62.1 \\

        NaVIDA~\cite{zhu2026navida}
        & $\times$ & $\times$ & $\times$ & $\checkmark$
        & \textbf{4.32} & \textbf{69.5}
        & \underline{61.4} & 54.7
        & \underline{5.23} & \underline{57.4}
        & \textbf{49.6} & \textbf{67.0} \\

        AdaGeoVLN~\cite{pham2026adageovln}
        & $\times$ & $\times$ & $\times$ & $\checkmark$
        & 5.27 & 60.7 & 55.7 & 51.4
        & 5.64 & 54.1 & 44.7 & 61.8 \\

        MonoDream~\cite{wang2026monodream}
        & $\times$ & $\times$ & $\times$ & $\checkmark$
        & 5.45 & 61.5 & 55.8 & 49.1
        & 6.38 & 49.4 & 40.9 & -- \\

        InternVLA-N1-S2~\cite{internnav2025}
        & $\times$ & $\times$ & $\times$ & $\checkmark$
        & 4.89 & 60.6 & 55.4 & 52.1
        & 6.41 & 49.5 & 41.8 & 62.6 \\

        NavFoM~\cite{zhang2026embodied}
        & $\times$ & $\times$ & $\times$ & $\checkmark$
        & -- & -- & -- & --
        & 5.51 & \underline{57.4} & 49.4 & 60.2 \\

        \midrule

        \rowcolor[RGB]{234,243,252}
        ReGeoVLN
        & $\times$ & $\times$ & $\times$ & $\checkmark$
        & \underline{4.63} & \underline{67.40}
        & \textbf{62.00} & \underline{56.70}
        & \textbf{5.13} & \textbf{58.00}
        & \underline{49.50} & \underline{66.7} \\

        \bottomrule
    \end{tabular}%
    }
\end{table*}

\paragraph{Performance Comparison.}
Table~\ref{tab:main_results} compares ReGeoVLN with existing methods
on the R2R-CE and RxR-CE Val-Unseen splits. ReGeoVLN achieves
competitive results on both benchmarks using monocular RGB
observations, without external depth sensors or odometry inputs.

On R2R-CE, ReGeoVLN achieves an NE of 4.63~m, an OSR of 67.40\%,
an SR of 62.00\%, and an SPL of 56.70\%. It ranks first in SR and
second in NE, OSR, and SPL among the listed methods. Compared with
NaVIDA, ReGeoVLN improves SR and SPL by 0.60 and 2.00 percentage
points, respectively, although its NE and OSR are less favorable.
Compared with JanusVLN, it improves SR by 1.50 percentage points
and achieves a comparable SPL, with a difference of only 0.10
percentage points.

On RxR-CE, ReGeoVLN obtains an NE of 5.13~m, an SR of 58.00\%,
an SPL of 49.50\%, and an nDTW of 66.7\%. It achieves the best NE
and SR among the listed methods. Compared with NaVIDA, it reduces
NE by 0.10~m and improves SR by 0.60 percentage points, while
its SPL and nDTW are lower by only 0.10 and 0.30 percentage
points, respectively. The results on both benchmarks show that
ReGeoVLN improves navigation success while maintaining competitive
path efficiency.

\begin{figure*}[t]
    \centering
    \includegraphics[width=\textwidth]{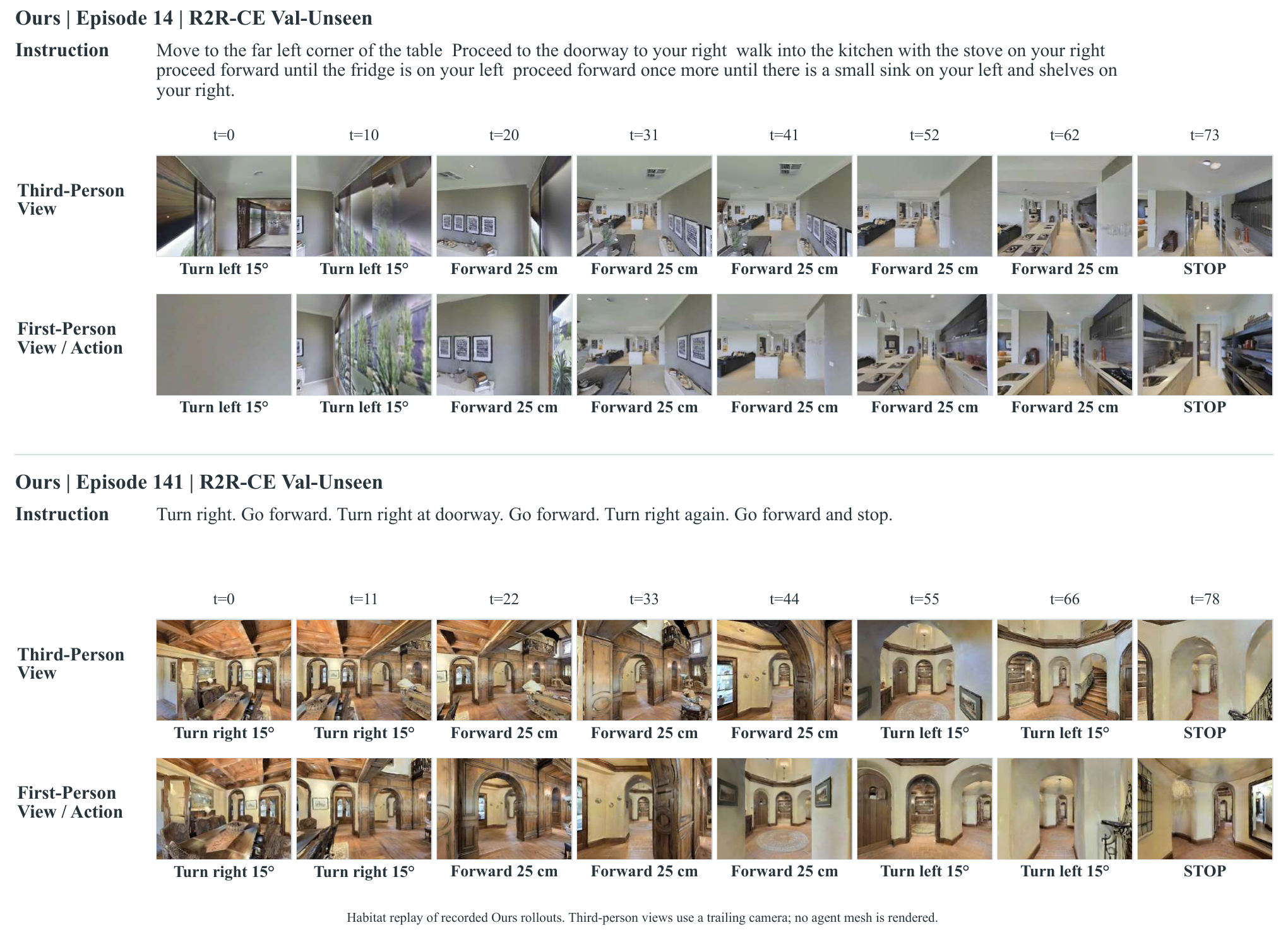}
    \caption{\textbf{Qualitative Navigation Results of ReGeoVLN.}
    Representative navigation episodes on R2R-CE Val-Unseen, showing
    third-person views, first-person observations, and corresponding actions.}
    \label{fig:result}
\end{figure*}

\begin{figure}[!htb]
    \centering
    \includegraphics[width=0.95\columnwidth]{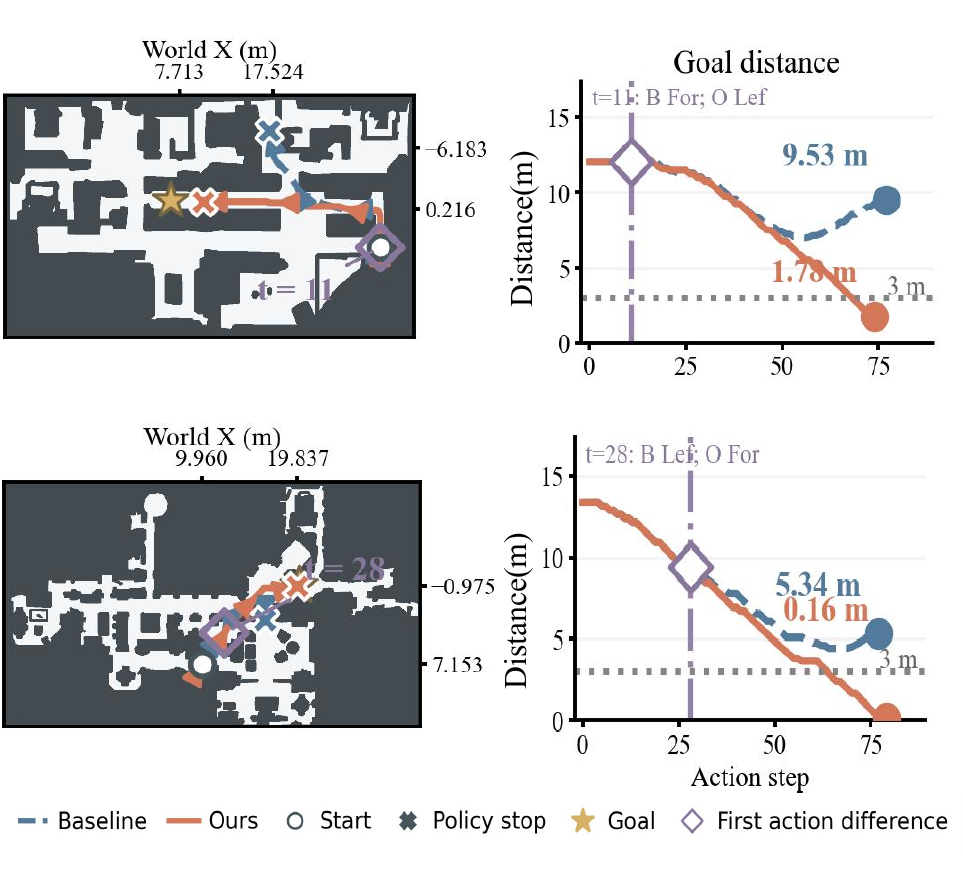}
    \caption{\textbf{Comparison of Navigation Trajectories and Distances to the Goal.}}
    \label{fig:result2}
\end{figure}

\noindent\textbf{Qualitative Results.}
Fig.~\ref{fig:result} shows representative navigation episodes
from the R2R-CE Val-Unseen split. The examples illustrate how
ReGeoVLN follows language instructions through successive forward
movements and heading adjustments across different indoor layouts,
including corridors, doorways, and interconnected rooms.

Fig.~\ref{fig:result2} further compares the navigation
trajectories and corresponding distances to the goal
for ReGeoVLN and the baseline in two representative episodes. Although the two methods initially
follow similar routes, their decisions differ at intermediate
steps. In the first episode, the baseline stops 9.53~m from the
goal, whereas ReGeoVLN continues toward the target and terminates
1.78~m away. The second episode shows a similar difference:
ReGeoVLN reduces the final goal distance from 5.34~m to 0.16~m.
These examples are consistent with the potential benefits of
action-conditioned geometric state learning and reliability-guided
supervision in maintaining progress toward the goal and reducing
premature stopping or unnecessary deviations.

\subsection{Ablation Study}

We conduct ablation studies on R2R-CE Val-Unseen to examine the
contributions of Adaptive Feature Fusion (F), Action-Conditioned
Geometric State Learning (S), and Reliability-Guided Transition
Supervision (R).

\paragraph{Component Ablation.}
Table~\ref{tab:component_ablation} reports the results of adding
the three components. Introducing adaptive feature fusion reduces
NE from 5.42~m to 5.20~m and improves OSR, SR, and SPL by 1.48,
1.46, and 3.23 percentage points, respectively. Adding
action-conditioned geometric state learning further reduces NE
to 4.71~m, while SR and SPL increase only slightly and OSR
decreases by 3.86 percentage points. This result shows that
action-conditioned geometric state learning alone does not
improve all navigation metrics consistently. With reliability-guided
transition supervision, the complete model reaches 62.00\% SR
and 56.70\% SPL, improving over the baseline by 5.28 and 5.17
percentage points, respectively. NE also decreases by 0.79~m,
while OSR increases by 2.21 percentage points. These results
indicate that reliability-guided supervision helps the model
make better use of geometric state transitions for navigation.

\begin{table}[t]
    \centering
    \caption{\textbf{Component ablation.}
    F: adaptive feature fusion;
    S: action-conditioned geometric state learning;
    R: reliability-guided transition supervision.
    $\times$ indicates that a component is disabled.}
    \label{tab:component_ablation}
    \small
    \setlength{\tabcolsep}{2pt}
    \renewcommand{\arraystretch}{1.15}
    \begin{tabular*}{\columnwidth}
        {@{\extracolsep{\fill}}lccccccc@{}}
        \toprule
        Model & F & S & R &
        NE$\downarrow$ & OSR$\uparrow$ &
        SR$\uparrow$ & SPL$\uparrow$ \\
        \midrule
        Base
        & $\times$ & $\times$ & $\times$
        & 5.42 & 65.19 & 56.72 & 51.53 \\

        +F
        & $\checkmark$ & $\times$ & $\times$
        & 5.20 & 66.67 & 58.18 & 54.76 \\

        +F+S
        & $\checkmark$ & $\checkmark$ & $\times$
        & 4.71 & 62.81 & 58.35 & 54.88 \\

        \midrule
        Ours
        & $\checkmark$ & $\checkmark$ & $\checkmark$
        & \textbf{4.63} & \textbf{67.40}
        & \textbf{62.00} & \textbf{56.70} \\
        \bottomrule
    \end{tabular*}
\end{table}

\paragraph{Adaptive Feature Fusion.}
We compare addition, concatenation, and adaptive fusion to
evaluate different ways of combining VGGT geometric features
with Qwen2.5-VL semantic representations. All three variants
use the same backbone and geometric features, without auxiliary
geometric state supervision. As reported in
Table~\ref{tab:fusion_ablation}, adaptive fusion achieves the
highest OSR, SR, and SPL, at 66.67\%, 58.18\%, and 54.76\%,
respectively. Compared with concatenation, it improves OSR,
SR, and SPL by 4.16, 0.10, and 0.31 percentage points,
respectively, although NE increases by 0.23~m. These results
suggest that adaptive fusion improves navigation success and
path efficiency, although it does not yield the lowest NE.

\begin{table}[t]
    \centering
    \caption{\textbf{Ablation of feature fusion strategies.}}
    \label{tab:fusion_ablation}
    \small
    \setlength{\tabcolsep}{3pt}
    \renewcommand{\arraystretch}{1.15}
    \begin{tabular*}{\columnwidth}
        {@{\extracolsep{\fill}}lrrrr@{}}
        \toprule
        Fusion Strategy &
        NE$\downarrow$ & OSR$\uparrow$ &
        SR$\uparrow$ & SPL$\uparrow$ \\
        \midrule
        Addition
        & 5.14 & 62.10 & 57.69 & 51.59 \\

        Concatenation
        & 4.97 & 62.51 & 58.08 & 54.45 \\

        Adaptive Fusion
        & 5.20 & 66.67 & 58.18 & 54.76 \\
        \bottomrule
    \end{tabular*}
\end{table}

\paragraph{Geometric State Learning and Transition Supervision.}
Table~\ref{tab:state_ablation} examines the effects of action
conditioning and reliability-guided transition supervision.
For geometric state learning, action-conditioned prediction
achieves the lowest NE and the highest SR and SPL among the
three configurations. Compared with prediction without action inputs,
it reduces NE from 4.92~m to 4.71~m and improves SR and SPL
by 0.64 and 0.94 percentage points, respectively, although
OSR decreases from 63.55\% to 62.81\%. This comparison suggests
that conditioning state prediction on executed actions provides
a more informative learning signal for subsequent geometric
representations, although the gains are not uniform across
navigation metrics.

For transition supervision, we compare uniform weighting,
hard consistency masking, and the proposed reliability weighting derived from depth reprojection. The latter estimates geometric consistency across frames using
predicted depth and camera motion. The resulting consistency
scores are then used to assign continuous weights to the losses
for geometric state prediction. Compared with uniform weighting, it
improves OSR, SR, and SPL by 4.59, 3.65, and 1.82 percentage
points, respectively, while reducing NE by 0.08~m. Compared
with hard consistency masking, it improves OSR, SR, and SPL
by 2.48, 2.26, and 1.09 percentage points, respectively,
and reduces NE by 0.05~m. These results support the use of
continuous reliability weights to account for differences
in geometric target consistency, rather than treating all
transitions equally or relying only on hard filtering.

\begin{table}[t]
    \centering
    \caption{\textbf{Ablation of geometric state learning
    and reliability-guided transition supervision.}}
    \label{tab:state_ablation}
    \small
    \setlength{\tabcolsep}{2pt}
    \renewcommand{\arraystretch}{1.12}
    \begin{tabular*}{\columnwidth}
        {@{\extracolsep{\fill}}lrrrr@{}}
        \toprule
        Configuration &
        NE$\downarrow$ & OSR$\uparrow$ &
        SR$\uparrow$ & SPL$\uparrow$ \\
        \midrule
        \multicolumn{5}{l}{
            \textit{Geometric State Learning}} \\

        Static Supervision
        & 5.16 & 64.23 & 57.24 & 53.11 \\

        Action-Free Prediction
        & 4.92 & 63.55 & 57.71 & 53.94 \\

        Action-Conditioned Prediction
        & 4.71 & 62.81 & 58.35 & 54.88 \\

        \midrule
        \multicolumn{5}{l}{
            \textit{Transition Supervision}} \\

        Uniform Weighting
        & 4.71 & 62.81 & 58.35 & 54.88 \\

        Hard Consistency Mask
        & 4.68 & 64.92 & 59.74 & 55.61 \\

        Reprojection-Based Weighting
        & \textbf{4.63} & \textbf{67.40}
        & \textbf{62.00} & \textbf{56.70} \\
        \bottomrule
    \end{tabular*}
\end{table}
\section{Conclusion}
\label{sec:conclusion}

In this paper, we presented ReGeoVLN, a geometry-aware
vision-language navigation framework that explicitly learns
latent geometric state transitions induced by navigation actions.
ReGeoVLN integrates visual-semantic and geometric representations
through gated feature fusion, providing complementary spatial
cues for navigation. We further introduced action-conditioned
geometric state learning to predict subsequent latent geometric
states from the current state and executed action, establishing
an explicit learning objective for action-dependent spatial
changes. To address the varying reliability of geometric targets,
we developed a reliability-guided supervision strategy that
uses depth reprojection consistency to adaptively weight the
transition loss. Experiments on R2R-CE and RxR-CE demonstrate
the effectiveness of ReGeoVLN, achieving competitive navigation
performance using only monocular RGB observations and language
instructions. Ablation studies further validate the contributions
of geometric feature fusion, action-conditioned state learning,
and reliability-guided transition supervision. These results
highlight the value of explicitly modeling action-induced
geometric changes as an additional learning signal for spatial
reasoning in vision-language navigation.
\section*{LLM Usage Statement}

No LLMs or generative Al tools were used in this work.
{
    \small
    \bibliographystyle{ieeenat_fullname}
    \bibliography{main}
}

\clearpage
\appendix

\twocolumn[{%
    \begin{center}
        {\LARGE\bfseries
        ReGeoVLN: Reliability-Guided Geometric State Learning for
        Vision-Language Navigation\par}

        \vspace{0.6em}

        {\large\bfseries Supplementary Material\par}
    \end{center}
    \vspace{0.8em}
}]
\setcounter{table}{0}
\renewcommand{\thetable}{S\arabic{table}}
\setcounter{figure}{0}
\renewcommand{\thefigure}{S\arabic{figure}}

\section{Additional Implementation Details}
\label{sec:supp_implementation}

\paragraph{Backbone and Trainable Components.} ReGeoVLN adopts Qwen2.5-VL-3B-Instruct as its navigation
backbone and uses a frozen VGGT-1B model to extract
geometric features. In the full model, the Qwen visual
backbone, original LLM weights, language modeling head,
and VGGT aggregator are frozen. The Qwen visual merger,
VGGT adapter, and LoRA parameters in the language model
are trainable. The geometric state readout, action
embedding, and transition predictor are also trained
for auxiliary geometric state learning.

The trainable components of the full model are
summarized in Table~\ref{tab:supp_trainable}.

\begin{table}[!ht]
    \centering
    \caption{Parameter configuration of the full ReGeoVLN model.}
    \label{tab:supp_trainable}
    \begin{tabular*}{0.95\columnwidth}{@{}l@{\extracolsep{\fill}}c@{}}
        \toprule
        Component & Configuration \\
        \midrule
        Qwen visual backbone & Frozen \\
        Qwen visual merger & Trainable \\
        Qwen LLM original weights & Frozen \\
        Qwen LLM LoRA & Trainable \\
        Language modeling head & Frozen \\
        VGGT-1B aggregator & Frozen \\
        VGGT adapter & Trainable \\
        Geometric state readout & Trainable \\
        Action embedding & Trainable \\
        Transition predictor & Trainable \\
        \bottomrule
    \end{tabular*}
\end{table}

\paragraph{VGGT Feature Extraction and Fusion Implementation.} We use spatial patch tokens from the penultimate
layer of the VGGT aggregator and exclude camera
and register tokens from the fusion branch.
Neighboring patches are grouped into $2\times2$
blocks and concatenated along the feature dimension,
followed by an MLP projection. The resulting feature
dimensions are listed in Table~\ref{tab:supp_feature_dims}.

\begin{table}[!t]
    \centering
    \caption{Feature dimensions in the VGGT fusion branch.}
    \label{tab:supp_feature_dims}
    \begin{tabular*}{0.95\columnwidth}{@{}l@{\extracolsep{\fill}}c@{}}
        \toprule
        Processing stage & Feature dimensions \\
        \midrule
        VGGT patch features & $18\times22\times2048$ \\
        $2\times2$ patch concatenation & $9\times11\times8192$ \\
        MLP projection & $9\times11\times2048$ \\
        \bottomrule
    \end{tabular*}
\end{table}

The projection MLP maps the concatenated features
through dimensions $8192\rightarrow1024\rightarrow2048$.
The projected features are then normalized and aligned
with the current image tokens from the Qwen visual merger.
In the gated residual fusion module, each token has
a single scalar gate that is shared across its
2048 feature channels.

\paragraph{Training Configuration.} We use a fusion-only ablation to isolate the effect
of geometric feature integration. In this setting,
the pretrained Qwen visual backbone, language model,
output head, and VGGT aggregator remain frozen.
Only the Qwen visual merger and the geometric
normalization, projection, and gating modules
are optimized. The geometric transition and
reliability supervision losses are disabled.

We train the model using AdamW with
$(\beta_1,\beta_2)=(0.9,0.95)$,
$\epsilon=10^{-8}$, and weight decay $0.01$.
The learning rates are $2\times10^{-6}$ for
the visual merger, $1\times10^{-5}$ for the
geometric projection modules, and $5\times10^{-6}$
for the gating module. A cosine learning rate
schedule with 5\% warmup is used, together with
gradient clipping at $1.0$.

Training runs for one epoch, with approximately
121,737 supervision samples and 7,609 optimizer
updates. The per-device batch size is 1, and
16 gradient accumulation steps give an effective
batch size of 16. Forward computation uses BF16
precision, while trainable parameters are maintained
in FP32. All fusion configurations use the same
training data and sample order to ensure a controlled comparison.

The training objective combines action cross-entropy
with an auxiliary STOP loss weighted by $0.2$.
These settings describe the fusion-only ablation.
The full ReGeoVLN model additionally uses LoRA
adaptation and geometric transition supervision.


\section{Additional Method Details}
\label{sec:supp_method}

\paragraph{Geometric Target State Construction.} The target geometric state is derived from the VGGT
features of the observation following the executed
action. We use 2048-dimensional features from the
penultimate aggregator layer. Register tokens are
average-pooled into one 2048-dimensional vector,
while spatial patch tokens are adaptively pooled
into a $2\times2$ grid, producing four additional
2048-dimensional vectors.

We apply LayerNorm to each of the five vectors
individually and concatenate them into a
10,240-dimensional descriptor. A fixed random
projection then maps this descriptor to 256
dimensions, followed by normalization to obtain
the geometric target state:
\begin{equation}
\mathbf{s}_{t+1}^{\mathrm{geo}}
=
\operatorname{Normalize}
\left(
\mathbf{W}_{\mathrm{rand}}
\mathbf{h}_{t+1}
\right),
\end{equation}
where
$\mathbf{h}_{t+1}\in\mathbb{R}^{10240}$
and
$\mathbf{W}_{\mathrm{rand}}
\in\mathbb{R}^{256\times10240}$.
The projection matrix remains fixed during training.

This target provides a compact latent description
of the subsequent observation rather than an
explicit 3D representation.

\paragraph{Action-Conditioned Transition Predictor.} We obtain the current policy state by mean-pooling
the fused visual tokens, applying LayerNorm, and
passing the result through a two-layer readout MLP.
The MLP maps the 2048-dimensional pooled feature
through a 512-dimensional hidden layer to a
256-dimensional policy state, with GELU activation.

Each executed action is represented by a discrete
Habitat primitive action ID and mapped to a
32-dimensional embedding using
\texttt{nn.Embedding(4, 32)}. We concatenate
this embedding with the 256-dimensional policy
state to form a 288-dimensional input.

The transition predictor consists of two linear
layers with dimensions
$288\rightarrow512\rightarrow256$ and a GELU
activation. It predicts the geometric state
of the next observation and is trained against
the corresponding target using Smooth L1 loss.

The primitive actions are listed in
Table~\ref{tab:supp_actions}.

\begin{table}[!ht]
    \centering
    \caption{Primitive actions used for geometric state transition learning.}
    \label{tab:supp_actions}
    \begin{tabular*}{0.95\columnwidth}{@{}c@{\extracolsep{\fill}}l@{}}
        \toprule
        Action ID & Primitive action \\
        \midrule
        0 & STOP \\
        1 & Move forward by 0.25 m \\
        2 & Turn left by $15^\circ$ \\
        3 & Turn right by $15^\circ$ \\
        \bottomrule
    \end{tabular*}
\end{table}

\paragraph{Depth Reprojection and Validity Handling.}For each transition $(I_t,a_t,I_{t+1})$,
VGGT processes the corresponding RGB observation
window jointly to estimate depth maps, camera
intrinsics, and camera poses. We assume camera
$z$-depth and use the world-to-camera pose convention.

The relative transformation from the source camera
to the target camera is computed as
\begin{equation}
\mathbf{T}_{t+1\leftarrow t}
=
\mathbf{T}_{cw}(t+1)
\mathbf{T}_{cw}(t)^{-1}.
\end{equation}
Source pixels are back-projected into 3D,
transformed into the target camera frame, and
projected onto the target image. The projected
depth is then compared with the sampled target
depth using the relative depth discrepancy
defined in the main paper.

Before computing the transition-level error,
we filter invalid and occluded projections.
Source pixels with invalid depth or camera pose
estimates are discarded. Transformed points must
also have positive depth, fall within the target
image boundaries, and map to valid target depth
values. When multiple source points project to
the same target pixel, z-buffering retains only
the nearest surface.

We also exclude points for which the target depth
indicates that a closer surface occludes the
projected source point. However, points with
substantially larger target depths are retained,
as these differences may reflect genuine geometric
inconsistencies.

The remaining pixel-wise discrepancies are
aggregated into a transition-level error using
a robust aggregation operator. We also calculate
the valid coverage ratio:
\begin{equation}
q_i =
\frac{N_{\mathrm{valid}}^{(i)}}
{N_{\mathrm{projected}}^{(i)}}.
\end{equation}
Transitions with too few valid correspondences
or insufficient coverage are excluded from
auxiliary supervision. An empty correspondence
set is not assigned zero reprojection error,
which would otherwise incorrectly indicate
perfect geometric consistency and treat missing correspondences as reliable geometric evidence.

The transition-level discrepancy is used to
calculate the reliability weight defined in
the main paper. Invalid transitions are excluded
from the reliability-guided loss, and the
auxiliary loss is skipped when a batch contains
no valid transitions. All reliability calculations
are performed during training only.

\begin{figure*}[t]
    \centering
    \includegraphics[width=\linewidth]{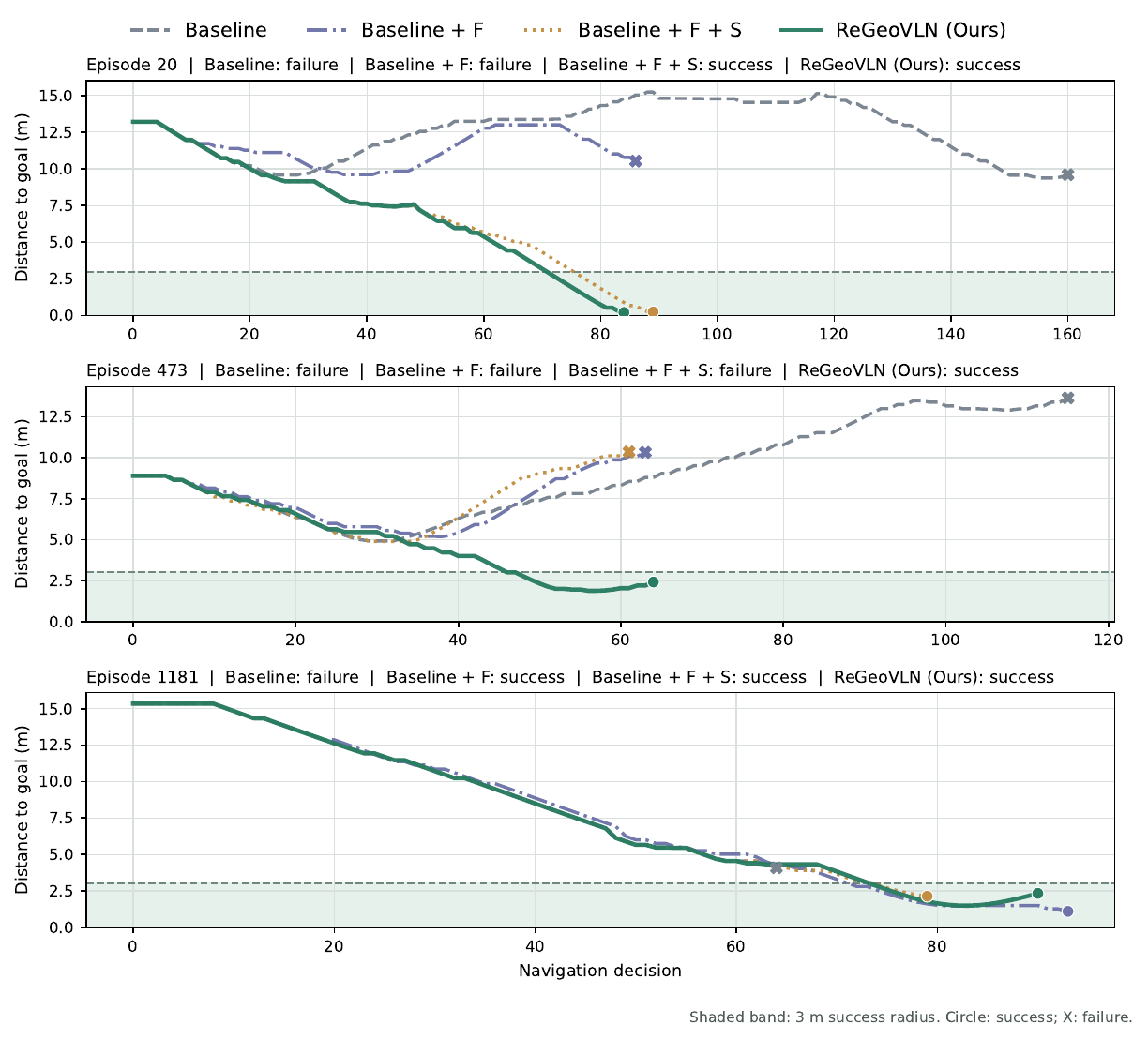}
    \caption{Goal-distance profiles of four ablation
    configurations on three representative episodes
    from R2R-CE Val-Unseen. The shaded region marks distances within 3 m of the goal. Circles and crosses denote
    successful and failed outcomes, respectively.}
    \label{fig:supp_goal_distance}
\end{figure*}
\section{Qualitative Ablation Analysis}
\label{sec:supp_qualitative}
\begin{figure*}[!ht]
    \centering
    \includegraphics[width=\linewidth]{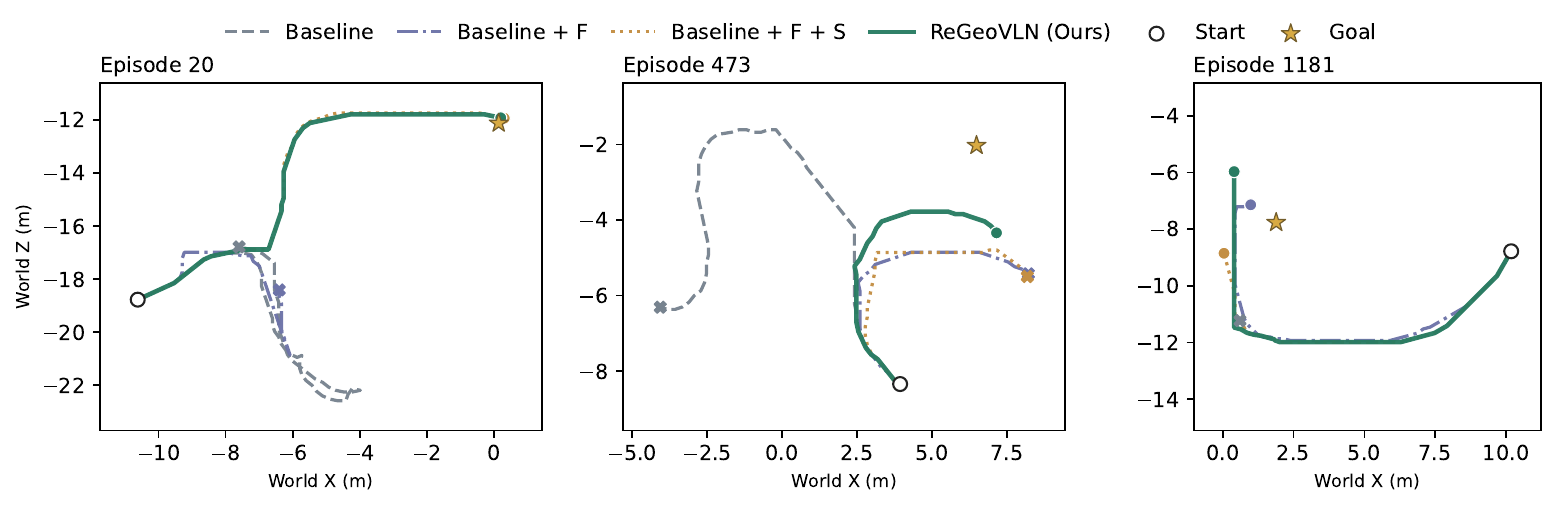}
    \caption{Navigation trajectories of four ablation
    configurations in world coordinates on three
    representative R2R-CE Val-Unseen episodes.
    Open circles indicate starting positions, and
    stars indicate goal locations.}
    \label{fig:supp_world_trajectories}
\end{figure*}
We compare four model configurations to examine
the effects of the proposed components:
Baseline, Baseline + F, Baseline + F + S,
and the full ReGeoVLN model. Three representative
episodes from R2R-CE Val-Unseen are selected.
We examine their navigation outcomes, goal-distance
profiles, trajectories in world coordinates,
and intermediate visual observations with
the corresponding actions.

Table~\ref{tab:supp_qualitative_results} summarizes
the final goal distances and navigation outcomes
for the four configurations. ReGeoVLN reaches
the success region in all three episodes, while
the other configurations show different failure
cases. The following comparisons provide examples
of how the three components affect navigation
under different conditions.

\begin{table*}[t]
    \centering
    \small
    \caption{Navigation outcomes and final goal distances
    of four ablation configurations on three representative
    R2R-CE Val-Unseen episodes. An episode is considered successful if the agent issues \texttt{STOP} at a geodesic distance of less than 3~m from the goal.}
    \label{tab:supp_qualitative_results}
    \begin{tabular*}{\linewidth}
    {@{\extracolsep{\fill}}lcccc@{}}
        \toprule
        Episode
        & Baseline
        & Baseline + F
        & Baseline + F + S
        & ReGeoVLN \\
        \midrule
        20
        & \shortstack{Failure\\(9.60 m)}
        & \shortstack{Failure\\(10.53 m)}
        & \shortstack{Success\\(0.25 m)}
        & \shortstack{Success\\(0.21 m)} \\

        473
        & \shortstack{Failure\\(13.65 m)}
        & \shortstack{Failure\\(10.32 m)}
        & \shortstack{Failure\\(10.35 m)}
        & \shortstack{Success\\(2.41 m)} \\

        1181
        & \shortstack{Failure\\(4.09 m)}
        & \shortstack{Success\\(1.09 m)}
        & \shortstack{Success\\(2.14 m)}
        & \shortstack{Success\\(2.33 m)} \\
        \midrule
        Successful episodes
        & 0/3
        & 1/3
        & 2/3
        & 3/3 \\
        \bottomrule
    \end{tabular*}
\end{table*}
\paragraph{Goal-Distance Progression.} Figure~\ref{fig:supp_goal_distance} shows how
the distance to the goal changes during navigation.
The shaded region marks distances within 3 m of the goal,
and circles and crosses indicate successful
and failed outcomes, respectively. In Episode 20, Baseline and Baseline + F move
closer to the goal at first but later move away.
By comparison, Baseline + F + S and ReGeoVLN
continue to reduce their goal distances and
enter the success region. This case suggests
that geometric feature fusion alone does not
prevent navigation failure, while action-conditioned
geometric state learning provides an additional
training signal. Episode 473 is more challenging. Although the
first three configurations reduce their distances
to the goal during part of the episode, none
enters the success region. ReGeoVLN, however,
reaches the goal region. This example illustrates
the benefit of adding reliability-guided transition
supervision to geometric feature fusion and
state learning. In Episode 1181, all three geometry-enhanced
configurations reach the success region, whereas
the Baseline does not. Baseline + F achieves
a smaller final goal distance than ReGeoVLN.
Thus, the full model does not produce the
smallest final distance in every episode.

\paragraph{Navigation Trajectories in World Coordinates.} Figure~\ref{fig:supp_world_trajectories} shows
the corresponding navigation trajectories in
world coordinates. Open circles mark the starting
positions, and stars indicate the goal locations. In Episode 20, the Baseline and Baseline + F
trajectories move away from the goal region,
whereas Baseline + F + S and ReGeoVLN follow
similar paths and reach the target. In Episode 473,
the first three configurations end outside the
success region, while ReGeoVLN takes a different
route and reaches the goal. In Episode 1181,
all three geometry-enhanced configurations reach
the goal region, although their final positions
differ. The Baseline remains outside the region. These trajectories show the spatial differences
behind the goal-distance profiles and provide
a closer view of how the configurations behave
across the three episodes.

\begin{figure*}[p]
    \centering
    \includegraphics[
        width=\linewidth,
        height=0.88\textheight,
        keepaspectratio
    ]{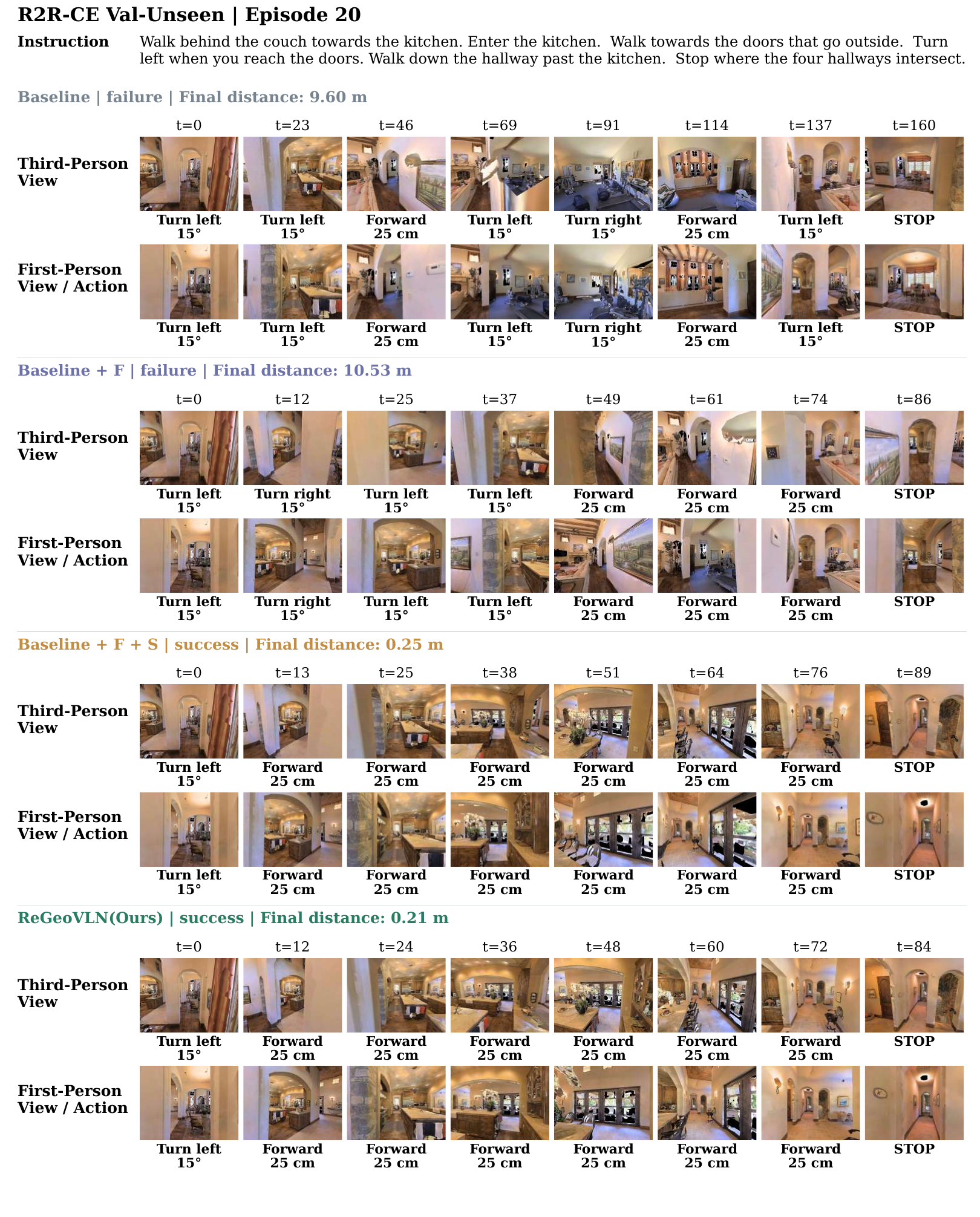}
    \caption{Visual observations and corresponding
    actions of four ablation configurations on
    Episode 20 from R2R-CE Val-Unseen. Third-person
    and first-person views are shown at selected
    navigation steps. Each frame precedes its
    corresponding labeled action.}
    \label{fig:supp_episode20}
\end{figure*}

\begin{figure*}[p]
    \centering
    \includegraphics[
        width=\linewidth,
        height=0.88\textheight,
        keepaspectratio
    ]{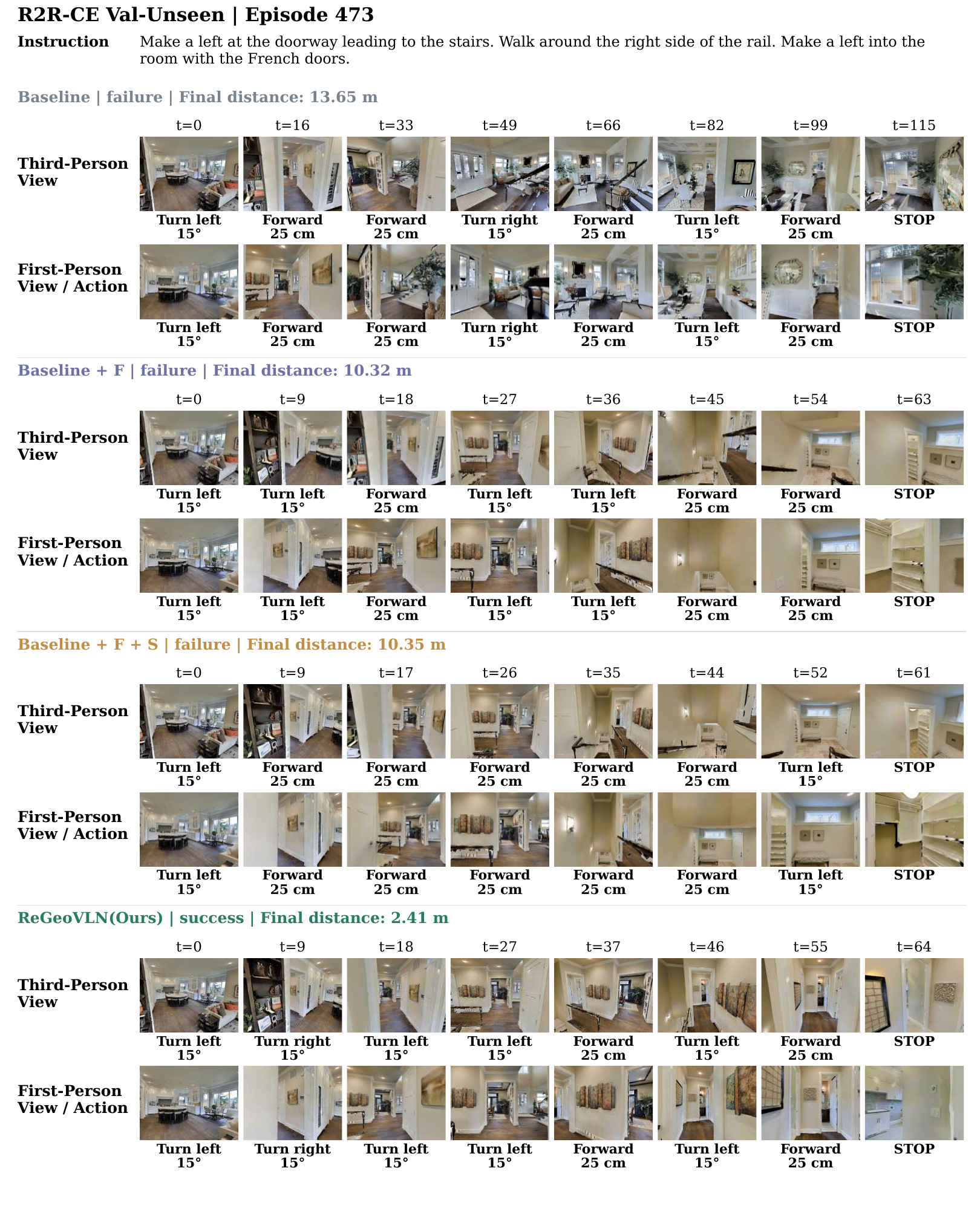}
    \caption{Visual observations and corresponding
    actions of four ablation configurations on
    Episode 473 from R2R-CE Val-Unseen. Third-person
    and first-person views are shown at selected
    navigation steps. Each frame precedes its
    corresponding labeled action.}
    \label{fig:supp_episode473}
\end{figure*}

\begin{figure*}[p]
    \centering
    \includegraphics[
        width=\linewidth,
        height=0.88\textheight,
        keepaspectratio
    ]{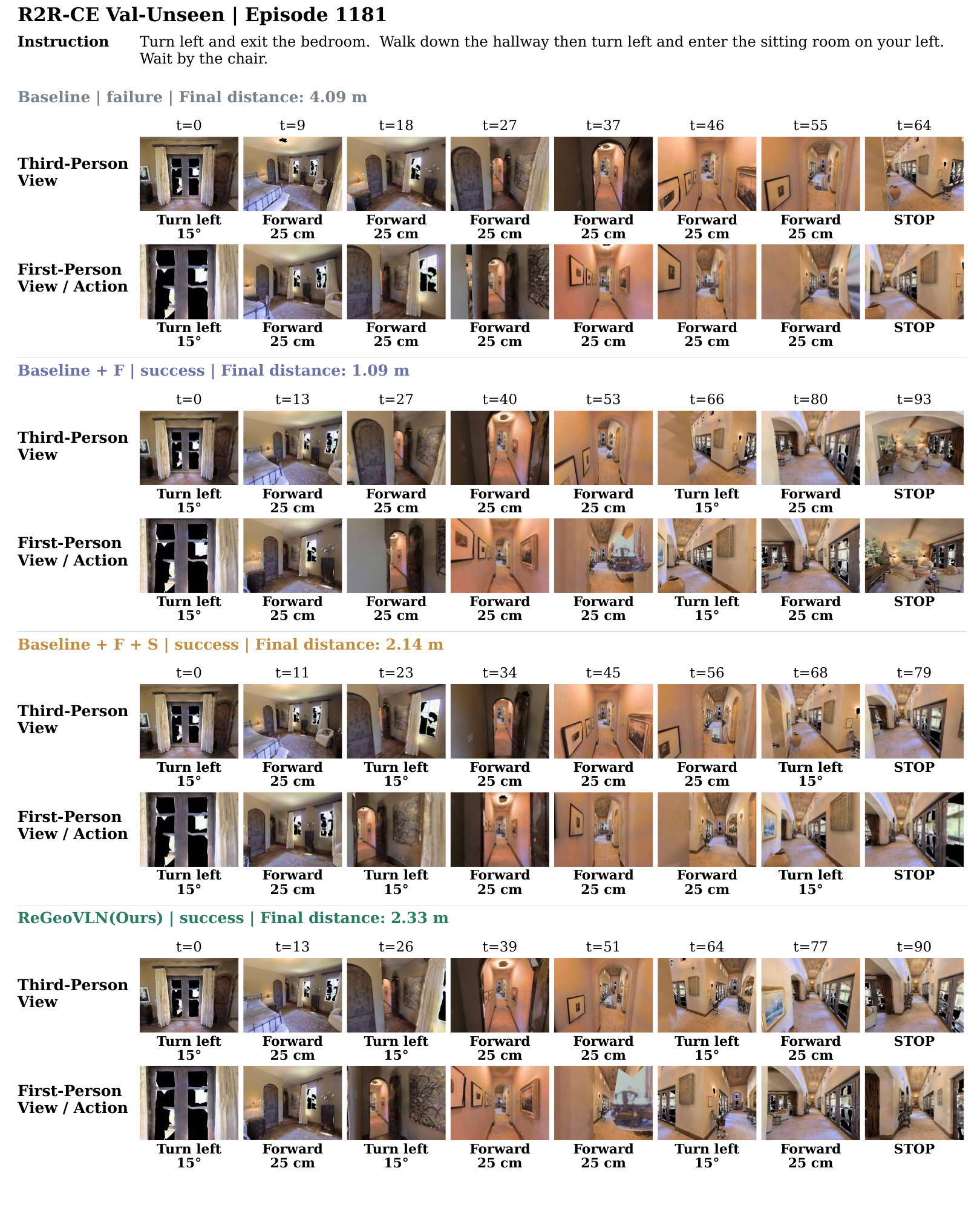}
    \caption{Visual observations and corresponding
    actions of four ablation configurations on
    Episode 1181 from R2R-CE Val-Unseen. Third-person
    and first-person views are shown at selected
    navigation steps. Each frame precedes its
    corresponding labeled action.}
    \label{fig:supp_episode1181}
\end{figure*}

\paragraph{Visual Observations and Action Sequences.} Figs.~\ref{fig:supp_episode20}, \ref{fig:supp_episode473}, and
\ref{fig:supp_episode1181} pair first-person and third-person
views with the actions executed at selected navigation steps.
These views show how the four configurations adjust their
heading, move through the scene, and decide when to stop. In Episode 20 (Fig.~\ref{fig:supp_episode20}), Baseline and
Baseline + F make several turns before stopping outside the
success region. Baseline + F + S and ReGeoVLN follow a similar
sequence: both turn left at the start and then take consecutive
forward steps that bring them into the success region. In Episode 473 (Fig.~\ref{fig:supp_episode473}), all three
ablated configurations stop outside the success region.
Baseline and Baseline + F make several turns along their
routes, while Baseline + F + S moves mostly forward before
a late left turn. ReGeoVLN adjusts its heading several times
early in the episode and is the only configuration to stop
within the success region. In Episode 1181 (Fig.~\ref{fig:supp_episode1181}), Baseline
turns left and proceeds forward but stops outside the success
region. The three configurations with geometric features
take different sequences of turns and forward steps, and
all three stop within the success region. Among them,
Baseline + F finishes closest to the goal.

\end{document}